\documentclass[twocolumn]{article}

\usepackage{arxiv}
\usepackage[utf8]{inputenc}
\usepackage[T1]{fontenc}
\usepackage{amsmath,amssymb}
\usepackage{booktabs}
\usepackage{graphicx}
\usepackage[numbers,sort&compress]{natbib}
\usepackage[font=small,labelfont=bf]{caption}
\usepackage{hyperref}
\usepackage{microtype}
\usepackage{enumitem}
\usepackage{xcolor}
\usepackage{listings}

\hypersetup{
  colorlinks=true,
  linkcolor=blue!55!black,
  citecolor=blue!55!black,
  urlcolor=blue!55!black,
  pdftitle={Superlog Photon 1.0: Matching Frontier LLM Accuracy in Log Anomaly Detection at 65,000x Lower Latency on CPU}
}

\title{Superlog Photon 1.0: Matching Frontier LLM Accuracy in Log Anomaly Detection at 65,000$\times$ Lower Latency on CPU}
\renewcommand{\shorttitle}{Superlog Photon 1.0: Frontier LLM Accuracy at 65,000$\times$ Lower Latency on CPU}

\author{
  \begin{tabular}[t]{c}
    \bfseries Arseniy Shishaev \\
    \normalfont Superlog \\
    \normalfont\texttt{arseniy@superlog.sh}
  \end{tabular}
  \hspace{3.5em}
  \begin{tabular}[t]{c}
    \bfseries Nicol\`{o} Magnante \\
    \normalfont Superlog \\
    \normalfont\texttt{nicolo@superlog.sh}
  \end{tabular}
}
\date{December 2, 2026}

\begin{document}

\twocolumn[
\begin{@twocolumnfalse}
\maketitle
\begin{abstract}
As software systems scale and AI-assisted development accelerates code churn, log templates and failure modes evolve too quickly for traditional supervised anomaly detectors, which break down on unseen systems. Recent 7B--8B LLM-based detectors transfer better across systems, but running them on GPUs over continuous high-volume log streams is prohibitively slow and expensive, and existing cross-system methods typically rely on offline warm-up splits rather than adapting live. Meanwhile, LLM-based agents can now serve as automated alert investigators that inspect escalated anomalies and return triage feedback online---allowing a fast CPU first-stage model to catch novel faults from day one while keeping investigator calls low and adapting to each system's alerting rules.

We present \textbf{Superlog Photon 1.0} (Photon), a CPU-first log anomaly detection model built for this two-stage triage loop on unseen systems with no offline warm-up phase. Photon pairs a compact \textbf{33.4M-parameter text encoder} for zero-shot scoring with lightweight online adaptation from investigator feedback and simple window-level signals.

Evaluated online from the first log line across \textbf{29.7 million log lines} from four unseen systems (BGL, Liberty, Spirit, and Thunderbird)---with each model trained only on the other three systems---Photon achieves \textbf{0.9894 Mean F1} (\textbf{0.9871 $\pm$ 0.0018} across 3 seeds), \textbf{0.9813 Mean Recall}, and \textbf{0.23\% mean window false discovery rate}, while running in \textbf{0.068--0.103\,ms per 100-line window on a single CPU core} ($10\times$--$85\times$ faster than reproduced LSTM/MoE baselines). Compared to escalating every unseen log template to an investigator, Photon cuts total calls by \textbf{39.5$\times$} (6,011 $\to$ 152 calls across 29.7M lines, filtering out \textbf{98.3\%} of benign templates); compared to Claude Opus with verdict caching, it matches F1 (0.9894 vs.\ 0.9893) with \textbf{3.65$\times$ fewer investigator calls} and \textbf{65,700$\times$ lower steady-state per-window latency}. On identical chronological 50/50 splits, Photon reaches \textbf{0.9809 Mean F1 (0.63\% FDR)} at a 1\% query budget and \textbf{0.9824} at 2\%, outperforming reproduced LogMoE (0.4747 at 1\%) and LogAction (0.8568 at 2\%, 0.4522 on BGL), and achieves \textbf{0.9800 F1 (0.20\% FDR)} on the LogAction 20-line BGL split.
\end{abstract}
\begin{quote}
\end{quote}
\vspace{10pt}
\end{@twocolumnfalse}
]

\section{Introduction}
With the growing adoption of AI-assisted software development, both the scale and complexity of production systems continue to increase. Faster code generation introduces novel failure modes and puts pressure on operational reliability---for example, Google's 2024 DORA report found that every 25\% increase in AI adoption was associated with an estimated 7.2\% drop in software delivery stability~\cite{dora2024}. As a result, maintaining system reliability requires substantially more monitoring effort.

Historically, log anomaly detection has taken a secondary role to static alerts and hand-written rules largely because high false-positive rates cause on-call alert fatigue. As software complexity grows and automated triage matures, we argue that anomaly detection is positioned to detect a much larger share of production faults.

Log-based anomaly detection has been studied extensively across several paradigms. Early unsupervised models~\cite{du2017deeplog,meng2019loganomaly,guo2021logbert} learned normal event sequences from historical training logs, but because they assume a largely static log vocabulary, unseen normal patterns and real-world noise severely limit their accuracy~\cite{le2022howfar}. Supervised models improve detection when labeled target-system data is available, yet prior work shows that they are brittle to \emph{log evolution} (newly introduced normal and anomalous templates) and cross-system distribution shifts, causing sharp accuracy drops on unseen systems~\cite{zhang2019logrobust,le2022howfar}. More recent work leverages pre-trained language models, transfer learning, and active learning to bridge systems~\cite{zhang2024metalog,guan2024logllm,logmoe2025,logaction2025,ye2025logicl,ocansey2025logtinyllm,liu2024logprompt}. However, cross-system transfer still suffers from domain gaps and cold-start degradation, while recent cross-system active-learning methods such as LogAction~\cite{logaction2025} confine querying to a static offline warm-up pool prior to evaluation rather than adapting continuously during live operation.

In our observation, the practical task of log-based anomaly detection has shifted in three key ways:
\begin{enumerate}[leftmargin=*]
  \item \textbf{Faster label staleness and log evolution.} Labeled fault data has always been scarce in production, and faster AI-assisted code churn makes existing labels and models go stale even more quickly as new services, log templates, and failure modes appear continuously~\cite{zhang2019logrobust,dora2024}. Strong cross-system transfer without an offline warm-up phase is therefore essential.
  \item \textbf{High log volumes vs.\ GPU inference cost.} Modern distributed systems routinely generate terabytes to petabytes of logs per day~\cite{he2021survey}. Running GPU-hosted 7B--8B LLMs across every incoming log line or window remains economically and latency-wise prohibitive under continuous 24/7 ingestion, making a sub-millisecond CPU first-stage detector strongly advantageous.
  \item \textbf{LLM-based agents as automated alert investigators.} Previously, alerts went straight to human operators, making every false positive costly in burnout. Today, LLM-based agentic systems have demonstrated strong capability in coding, root-cause investigation, and incident remediation~\cite{jimenez2024swebench,chen2024rcacopilot,wang2024rcagent,chen2025aiopslab}. Such agents can inspect escalated candidates, filter out false positives before paging a human, and supply verified triage verdicts back to the detector for online learning.
\end{enumerate}

Motivated by this shift, we pair a fast CPU anomaly detector with an LLM-based investigator in a two-stage triage loop. The detector acts as a cheap candidate generator that escalates suspicious log patterns to the investigator; the investigator labels each escalated pattern as a real fault or a false positive and feeds that decision back to the detector. Under this setup, the investigator converts false positives from \emph{human alert fatigue} into a \emph{bounded compute cost}. No offline labeled warm-up phase is required: the detector predicts from the first log line using a pre-trained semantic prior, escalates a small number of early alerts to maintain high recall on novel faults, and learns which alerts matter for that specific system as it runs---while calling the investigator far less often than checking every new template ($39.5\times$ fewer calls in our experiments).

We therefore formulate \textbf{Triage-Assisted Streaming Log Anomaly Detection}, an online evaluation protocol starting from the first log line with deduplicated triage feedback, and introduce \textbf{Photon}, making four concrete contributions:
\begin{enumerate}[leftmargin=*]
  \item \textbf{Protocol \& Benchmark Audit (Sections~\ref{sec:protocol}--\ref{sec:audit}):} We formalize Triage-Assisted Streaming Log Anomaly Detection and report four operational metrics (Window F1/Recall, Window Alert FDR, Unnecessary Oracle-Call Rate, and Benign-Template FPR). We show that LogLLM's standard masking erases zero-counter polarity (\texttt{0 -> <*>}), that prepending structured levels (\texttt{FATAL}) hurts BGL zero-shot AUROC ($0.750 \to 0.657$), and that Thunderbird's 97.4\% distinct-pattern FP rate stems from a 0.55\% base rate and incomplete 2005 regex ground truth.
  \item \textbf{Pretrained 33.4M-Parameter Text Encoder (Section~\ref{sec:distill}):} We pretrain a 33.4M-parameter bidirectional text encoder ($\approx 28\text{s}$ on a 40-core GPU) on source log templates using multi-level operational severity and fault labels (generated offline with an 8B LLM) alongside per-source alert heads. On unseen target systems, the $240\times$ smaller encoder matches or exceeds the 8B LLM's zero-shot AUROC on 3 of 4 systems.
  \item \textbf{Online Adaptation \& Window-Level Signals (Sections~\ref{sec:online}--\ref{sec:beh}):} We adapt to each target system online without retraining the encoder by combining a lightweight Ridge classifier over text embeddings, lexical n-grams, and optional log levels with nearest-neighbor similarity to past verdicts, window-level burst signals ($+3.3\,\mu\text{s}$/window), and automatic threshold adjustment to control false alarms.
  \item \textbf{Sub-0.1\,ms CPU Verification \& Audits (Sections~\ref{sec:results}--\ref{sec:ablations}):} Using a compiled C masker, Photon runs in 0.068--0.103\,ms per 100-line window on 1 CPU core, cuts investigator calls by $39.5\times$ vs.\ escalating every unseen pattern, passes an LLM paraphrase leakage audit with zero degradation, and achieves 0.9800 F1 (0.20\% Win FDR) on the LogAction BGL 20-line split.
\end{enumerate}

\section{Problem Formulation and Evaluation Protocol}
\label{sec:protocol}

\subsection{Triage-Assisted Streaming Log Anomaly Detection}
In production, alerting operates on individual log lines or templates, whereas standard academic benchmarks evaluate on fixed non-overlapping windows $W_1, \dots, W_M$ of $L = 100$ chronologically ordered lines (a window is anomalous, $Y_t = 1$, if at least one line in $W_t$ is labeled as an anomaly). We keep 100-line windows for scoring so our accuracy numbers are directly comparable to prior work.

Starting from the first log line of an unseen target system $T$ with no offline warm-up phase, each window $t = 1, \dots, M$ is processed online:
\begin{enumerate}[leftmargin=*]
  \item \textbf{Predict:} Each incoming log line is masked into a template ID $\{u_{t,1}, \dots, u_{t,L}\}$. The model decides whether to raise an alert ($\hat{Y}_t \in \{0,1\}$), outputs an anomaly score $s_t \in [0,1]$, and---when alerting---picks the most suspicious unseen template(s) $S_t$ (by default, at most $k_{\max} = 1$ per window) to send to the investigator.
  \item \textbf{Investigator feedback (on alerts only):} Whenever the model alerts on a template $u \in S_t$ it has not asked about before, it queries an oracle (representing the automated investigator using the ground-truth template label $v(u) \in \{0,1\}$: fault or benign) and caches the verdict so the same template is never queried twice. The model then updates itself from that verdict. (We study noisy investigators in Section~\ref{sec:ablations}.)
  \item \textbf{No feedback on normal windows:} If the model does not alert ($\hat{Y}_t = 0$), it receives no labels and may update only unsupervised statistics from the logs seen so far (\texttt{observe\_normal}).
\end{enumerate}

\subsection{Metrics}
Let $\mathcal{J}$ denote the set of distinct templates escalated to the oracle and $\mathcal{U}_{\text{benign}}$ the set of distinct benign templates in $T$. Alongside full-stream and last-50\% Window F1/Precision/Recall (with 95\% 200-window block-bootstrap CIs), we report:
\begin{itemize}[leftmargin=*]
  \item \textbf{Window Alert FDR:} $\mathrm{WinFDR} = \mathrm{FP}_{\text{win}} / (\mathrm{TP}_{\text{win}} + \mathrm{FP}_{\text{win}})$.
  \item \textbf{Unnecessary Oracle-Call Rate (Pattern FP \%):} $\mathrm{PatFP} = |\{u \in \mathcal{J} : v(u) = 0\}| / |\mathcal{J}|$, measuring what fraction of templates sent to the investigator were false alarms.
  \item \textbf{Benign-Template FPR:} $\mathrm{BenFPR} = |\{u \in \mathcal{J} : v(u) = 0\}| / |\mathcal{U}_{\text{benign}}|$. Unlike $\mathrm{PatFP}$ (which divides by investigator calls and can appear high whenever true faults are rare), $\mathrm{BenFPR}$ divides by all unique normal templates in the system---measuring what fraction of normal templates ever triggered a call.
  \item \textbf{First-occurrence weighted recall (\texttt{wFirst R}):} Measures detection on the very first window each fault template appears.
\end{itemize}

\subsection{Cross-System Evaluation}
Across $\mathcal{S} = \{\text{BGL, Liberty, Spirit, Thunderbird}\}$, we evaluate on each held-out target system $T \in \mathcal{S}$ after training strictly on the other three ($\mathcal{S} \setminus \{T\}$). All encoder weights, normalization statistics, thresholds, and hyperparameters are fitted and tuned exclusively on $\mathcal{S} \setminus \{T\}$, with no access to target-system logs prior to evaluation.

\section{Audit of Log Benchmarks and Preprocessing}
\label{sec:audit}

Following LogLLM~\cite{guan2024logllm}---a standard LLM-based log anomaly detection baseline on these four benchmarks---we normalize raw log lines into templates by replacing variable fields (such as IP addresses, timestamps, hex IDs, and numbers) with \texttt{<*>} placeholders, using the same masking rules implemented in C (\texttt{\_fastmask.c}) for speed (Table~\ref{tab:audit}).

\begin{table*}[t]
\centering
\small
\caption{Overview of the four benchmark streams under LogLLM masking (100-line windows).}
\label{tab:audit}
\resizebox{\textwidth}{!}{%
\begin{tabular}{lrrrrrrrr}
\toprule
System & Lines & Anom \% & Windows & Anom Win \% & Tpls & Fault Tpls & Source Overlap & Ceiling F1 \\
\midrule
BGL & 4,747,963 & 7.34\% & 47,479 & 10.11\% & 600 & 72 & \textbf{0 / 72} & 0.9997 \\
Liberty & 10,000,000 & 32.57\% & 100,000 & 70.79\% & 1,545 & 25 & 13 / 25 & 1.0000 \\
Spirit & 5,000,000 & 15.30\% & 50,000 & 39.47\% & 1,699 & 24 & 13 / 24 & 1.0000 \\
Thunderbird & 10,000,000 & 3.54\% & 100,000 & 38.26\% & 1,736 & 10 & \textbf{0 / 10} & 1.0000 \\
\bottomrule
\end{tabular}
}
\end{table*}

Two findings guide Photon's preprocessing and model design:
\begin{enumerate}[leftmargin=*]
  \item \textbf{Standard log masking hides whether an error count is zero, and raw log levels can be misleading.} LogLLM replaces every number in a log line---including \texttt{0}---with \texttt{<*>}, which makes a harmless message like \texttt{data storage interrupt.. 0} look identical to a real error like \texttt{data storage interrupt.. 1}. Keeping \texttt{0} as its own \texttt{<0>} token fixes this. Including the log level (\texttt{FATAL}, \texttt{INFO}, \texttt{ERROR}) in the text passed to the zero-shot model also hurts accuracy on BGL (AUROC $0.750 \to 0.657$), because BGL has $\sim$507k normal lines labeled \texttt{FATAL} versus 348k anomalous ones. Instead, we keep log levels out of the zero-shot text and only pass them to the online adapter, so it can learn whether a level like \texttt{FATAL} actually signals a fault on a given system.
  \item \textbf{Narrow 2005 HPC alert scripts and base-rate skew.} On Thunderbird (with \texttt{<0>} preserved), only 10 of 1,813 templates are labeled anomalous (0.55\% base rate), with one template accounting for 99.96\% of anomalous lines, while genuine crashes (\texttt{segfault}, \texttt{Out of Memory}, \texttt{Device in FATAL state}) are labeled benign.
\end{enumerate}

\section{Method: Photon 1.0}
\label{sec:method}

\begin{figure*}[t]
\centering
\includegraphics[width=\textwidth]{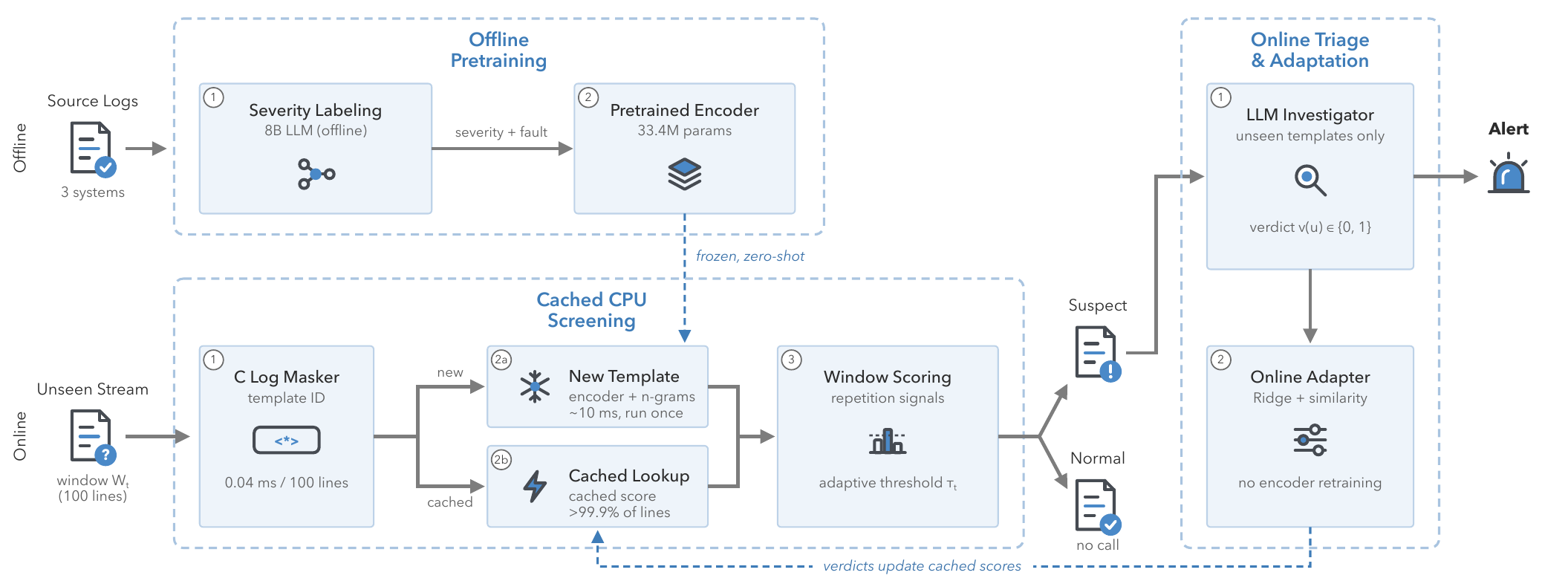}
\caption{Overview of Photon 1.0: offline severity and fault pretraining (Stage~1, top left), cached sub-0.1\,ms CPU screening with a C masker (Stage~2, bottom), and triage-assisted online adaptation (Stage~3, right). Investigator verdicts are written back into the template cache.}
\label{fig:overview}
\end{figure*}

Photon stays fast by running its neural encoder only once for each new log template and caching the result. When the same template appears again---which happens for $>99.9\%$ of log lines---Photon looks up its cached score, adds simple window-level repetition signals (Section~\ref{sec:beh}), and raises an alert if the score exceeds a threshold $\tau_t$ that adjusts automatically as feedback arrives (Figure~\ref{fig:overview}).

\subsection{Offline Pretraining of the 33.4M Text Encoder}
\label{sec:distill}
To build rich zero-shot supervision over source templates without manual annotation, we generate two complementary pretraining targets offline for every source template $u$ using an 8B-parameter LLM (with no system names, dataset names, or ground-truth labels; single forward pass per unique template, \texttt{use\_cache=False}, \texttt{logits\_to\_keep=1}):
\begin{enumerate}[leftmargin=*]
  \item A \textbf{5-level severity score} $p_5(u) \in \Delta^4$ over ratings $\{0,1,2,3,4\}$ (normal status $\to$ critical crash), along with the log-odds of a serious or critical rating (\texttt{3} or \texttt{4}) vs.\ normal/warning (\texttt{0}--\texttt{2}): $s_{34}(u) = \log \frac{p_5(3)+p_5(4)}{p_5(0)+p_5(1)+p_5(2)}$.
  \item A \textbf{binary fault score} $y_{\text{yn}}(u) = \ell(\text{Yes}) - \ell(\text{No})$, bounded at $[-25, +35]$ rather than a tight $[-10, 10]$ cap so severe faults keep their relative ranking.
\end{enumerate}

Our 33.4M encoder (\texttt{student\_v3.py}) fine-tunes the top 6 layers of a 12-layer bidirectional sentence encoder (33,363,082 parameters; bottom 6 layers and embeddings frozen) with CLS pooling and $L_2$ normalization into $e_\theta(u) \in \mathbb{S}^{383}$. Linear heads predict $\hat{\ell}_5(u)$, $\hat{s}_{34}(u)$, $\hat{y}_{\text{yn}}(u)$, and a source-specific alert logit $\hat{r}_s(u) = w_{\text{src}}^\top e_\theta(u) + b_s$ (at target inference time, the mean source bias $\bar{b}$ is used). Training for 4 epochs (batch size 128, 8\% word dropout, AdamW with $\eta_{\text{backbone}} = 4\times 10^{-5}$ and $\eta_{\text{head}} = 3\times 10^{-3}$) minimizes:
\begin{equation}
\begin{aligned}
  \mathcal{L} &= \mathrm{KL}\!\left(p_5 \,\|\, \mathrm{softmax}(\hat{\ell}_5)\right)
  + \mathcal{L}_{\mathrm{Huber}}\!\left(\hat{s}_{34}, \tfrac{s_{34}}{5}\right) \\
  &\quad + 0.7\,\mathcal{L}_{\mathrm{Huber}}\!\left(\hat{y}_{\mathrm{yn}}, \tfrac{y_{\mathrm{yn}}}{10}\right)
  + 0.6\,\mathcal{L}_{\mathrm{WBCE}}(\hat{r}_s, y) \\
  &\quad + 0.25\left(1 - e_\theta(u)^\top e_{\mathrm{pre}}(u)\right),
\end{aligned}
\end{equation}
where $\mathcal{L}_{\mathrm{WBCE}}$ applies per-source positive weight $\min(25, N_{\text{neg}}^{(s)} / N_{\text{pos}}^{(s)})$ and $e_{\mathrm{pre}}(u)$ is the frozen pretrained encoder embedding. On target $T$, each head is standardized using source-only statistics and combined into the initial score $z_0(u) = 2(w_{\text{sev}}\tilde{s}_{34}(u) + w_{\text{yn}}\tilde{y}_{\text{yn}}(u) + w_{\text{src}}\tilde{r}(u))$.

\subsection{Online Adaptation}
\label{sec:online}
Text embeddings alone sometimes confuse templates that use similar words (e.g., \texttt{program interrupt: imprecise exception.. <0>} vs.\ a real interrupt) or come from a noisy service prefix (\texttt{gmond:}, \texttt{ib\_sm.x:}). To adapt online without retraining the encoder or fitting a vocabulary on target logs, we represent each template by concatenating its frozen text embedding with hashed word, character, and prefix n-grams (via \texttt{HashingVectorizer}), plus a one-hot log-level indicator when the log format includes one:
\begin{equation}
\begin{aligned}
  h(u) = \mathrm{norm}\!\Big[&\,0.65\,e_{\mathrm{pre}}(u) \;\|\; 0.45\,\phi_{\mathrm{word}_{1\text{--}2}}^{1024}(u) \;\|\; 0.35\,\phi_{\mathrm{char}_{3\text{--}5}}^{1024}(u) \\
  &\;\|\; 0.55\,\phi_{\mathrm{prefix}_{1\text{--}3}}^{512}(u) \;\|\; 0.85\,\mathbf{1}_{\mathrm{level}}(u)\,\Big],
\end{aligned}
\end{equation}
where $\mathbf{1}_{\mathrm{level}}(u)$ is zero when no structured level exists.

Once $n_{\text{neg}} \ge 3$ benign verdicts are observed, Photon fits a dual-space Ridge direction $w_{\text{ridge}}$ ($\lambda = 2.0$) between target faults plus faded source fault examples (total weight $\alpha_{\text{anc}} / (1 + 0.5 n_{\text{pos}})$, $\alpha_{\text{anc}} = 0.35$) and target benigns, class-balanced and centered at $c = \frac{1}{2}(\mu_+ + \mu_-)$. Mixing in source fault examples prevents a single target fault from suppressing unrelated fault types. We combine this bounded Ridge adjustment with nearest-neighbor similarity to past verdicts in \emph{frozen} pretrained embedding space (avoiding fine-tuned embedding collapse), activated only above high similarity thresholds calibrated on the training systems $(\rho_+, \rho_-) = (q_{95.0}, q_{99.4})$:
\begin{equation}
\begin{aligned}
  z_{\mathrm{static}}(u) &= z_0(u)
  + \gamma_{\mathrm{ridge}}\,\mathrm{clip}\!\left(w_{\mathrm{ridge}}^\top (h(u) - c), -1.5, 1.5\right) \\
  &\quad + \alpha_+ \!\left[\frac{\max_{p \in \mathcal{F}} e_{\mathrm{pre}}(u)^\top e_{\mathrm{pre}}(p) - \rho_+}{1 - \rho_+}\right]_+ \\
  &\quad - \alpha_- \!\left[\frac{\max_{q \in \mathcal{B}} e_{\mathrm{pre}}(u)^\top e_{\mathrm{pre}}(q) - \rho_-}{1 - \rho_-}\right]_+,
\end{aligned}
\end{equation}
with $\gamma_{\mathrm{ridge}} = 3.5$, $\alpha_+ = 2.0$, $\alpha_- = 2.5$. Confirmed faults immediately trigger alerts ($\text{score} = 1.0$, zero new oracle calls); confirmed benigns are skipped.

\subsection{Window-Level Signals and Automatic Threshold Adjustment}
\label{sec:beh}
During a fault storm, a 100-line window often repeats 1--2 templates instead of the usual 15--30, with one template taking up most of the window. Photon tracks an exponential moving average of unique templates per window $\bar{\nu}_t$ updated \emph{only} on windows predicted as normal ($\beta_\nu = 0.99$). For a window with $\nu_t$ unique templates and template count $c_t(u)$, Photon computes two repetition boosts:
\begin{equation}
\begin{aligned}
  b_{\mathrm{div}}(t) &= w_{\mathrm{div}}\,\mathrm{clip}\!\left(-\log\!\left(\tfrac{\nu_t}{\bar{\nu}_t + 1} + 0.15\right), -1.5, 2.0\right), \\
  b_{\mathrm{burst}}(t,u) &= w_{\mathrm{burst}}\,[\log(1 + c_t(u)) - 1]_+,
\end{aligned}
\end{equation}
and applies $z(t,u) = z_{\mathrm{static}}(u) + \mathbf{1}[z_{\mathrm{static}}(u) \ge z_{\mathrm{gate}}]\,(b_{\mathrm{div}}(t) + b_{\mathrm{burst}}(t,u))$ with $z_{\mathrm{gate}} = 1.0$. Requiring $z_{\mathrm{static}}(u) \ge z_{\mathrm{gate}}$ prevents harmless repetitive status messages (such as \texttt{No topology change}) from firing false alarms while helping catch ambiguous faults.

Finally, the alert threshold $\tau_t$ adjusts automatically using a smoothed false-discovery rate estimate $\widehat{\mathrm{FDR}}_t = F_t / (A_t + n_0)$ ($n_0 = 20$, decay $0.96$). Observed false-positive alerts step $\tau_t$ up by $+0.015$ (when $\widehat{\mathrm{FDR}}_t > 0.06$ or consecutive FPs $\ge 4$); true alerts step $\tau_t$ down by $-0.005$ (when $\widehat{\mathrm{FDR}}_t < 0.036$); predicted-normal windows slowly relax $\tau_t$ toward its default $\tau_{\mathrm{base}}$ by $-0.001$/window, preventing quiet startup stretches from pushing the threshold permanently to the ceiling.

\section{Results}
\label{sec:results}

All experiments run on an 18-core CPU / 40-core GPU workstation with 64\,GB unified memory. Encoder pretraining takes 25--35\,s per fold on the GPU (27.95\,s for the frozen 4-system model); all online inference and latency measurements run pinned to \textbf{1 CPU core}.

\subsection{Zero-Shot Ranking: Pretrained 33.4M Encoder vs.\ 8B LLM}
Without any feedback from the target system, the pretrained 33.4M encoder matches or exceeds the $240\times$ larger 8B LLM in zero-shot AUROC on 3 of 4 unseen systems: BGL (8B Sev34 0.8323/0.3879 vs.\ Photon 0.7544/0.3866 AUROC/AP), Liberty (0.7878/0.0697 vs.\ \textbf{0.8967/0.0859}), Spirit (0.8461/0.1052 vs.\ \textbf{0.9254/0.0882}), and Thunderbird (0.8927/0.0299 vs.\ \textbf{0.8970/0.0328}).

\subsection{Main Online Evaluation Results}

\begin{table*}[t]
\centering
\small
\caption{Photon 1.0 online evaluation results across 29.7M log lines from four unseen systems.}
\label{tab:main}
\resizebox{\textwidth}{!}{%
\begin{tabular}{lrrrrrrr}
\toprule
Target & Win FDR & Pat FP \% (FP/Calls) & BenFPR & Full F1 [95\% CI] & Last-50\% F1 & Recall & wFirst R \\
\midrule
BGL & \textbf{0.71\%} & \textbf{47.3\%} (35/74) & \textbf{5.2\%} & \textbf{0.9751} [0.972,0.978] & \textbf{0.9544} & \textbf{0.9579} & \textbf{0.9109} \\
Liberty & \textbf{0.02\%} & \textbf{68.4\%} (13/19) & \textbf{0.8\%} & \textbf{0.9957} [0.995,0.996] & \textbf{0.9966} & \textbf{0.9917} & 0.2392 \\
Spirit & \textbf{0.08\%} & \textbf{80.0\%} (16/20) & \textbf{0.9\%} & \textbf{0.9912} [0.990,0.992] & \textbf{0.9764} & \textbf{0.9833} & \textbf{0.9971} \\
Thunderbird & \textbf{0.10\%} & \textbf{97.4\%} (38/39) & \textbf{2.1\%} & \textbf{0.9956} [0.995,0.996] & \textbf{0.9987} & \textbf{0.9923} & 0.0016 \\
\textbf{MEAN} & \textbf{0.23\%} & \textbf{73.3\%} (38.0 calls) & \textbf{2.2\%} & \textbf{0.9894} & \textbf{0.9815} & \textbf{0.9813} & 0.5372 \\
\bottomrule
\end{tabular}
}
\end{table*}

Across three independent pretraining seeds, results remain highly stable (overall Mean F1 $= \mathbf{0.9871 \pm 0.0018}$, Win FDR $= 0.21\% \pm 0.01\%$, Calls $= 36.7 \pm 1.0$). Compared against escalating every unseen template to an oracle (Table~\ref{tab:baselines}), Photon cuts total oracle calls by \textbf{39.5$\times$} (6,011 $\to$ 152 calls), filtering 98.3\% of all normal templates, and cuts calls by $7.6\times$ vs.\ Keyword + Verdict Cache while raising BGL F1 from 0.8682 to 0.9751.

\begin{table*}[t]
\centering
\small
\caption{Online detection and triage comparison across all 4 systems (29.7M lines, 6,011 unique templates, 5,872 benign), including Claude Opus.}
\label{tab:baselines}
\resizebox{\textwidth}{!}{%
\begin{tabular}{lrrrrrr}
\toprule
Method & Total Calls & Unnecessary (Pat FP \%) & BenFPR & Mean Win FDR & Mean F1 (BGL) & Latency / Win \\
\midrule
Query Every New Pattern & 6,011 & 5,872 (97.7\%) & 100.0\% & --- & $\approx$0.999 & --- \\
Keyword Filter (0-shot) & 1,157 & 1,074 (92.8\%) & 18.3\% & 49.17\% & 0.6488 (0.392) & $<$0.05\,ms \\
Keyword + Verdict Cache & 1,157 & 1,074 (92.8\%) & 18.3\% & 0.69\% & 0.9616 (0.868) & $<$0.05\,ms \\
Claude Opus (0-shot, best thr=70) & 690 & 594 (86.1\%) & 11.5\% & 22.63\% & 0.8544 (0.700) & 5,515\,ms \\
Claude Opus + Cache (thr=80, matched calls) & 161 & 121 (75.2\%) & 2.1\% & 13.81\% & 0.3870 (0.544) & 4,591\,ms/tpl \\
Claude Opus + Cache (thr=65, matched F1) & 555 & 473 (85.2\%) & 8.6\% & 0.64\% & 0.9893 (0.976) & 4,591\,ms/tpl \\
\textbf{Photon 1.0} & \textbf{152} & \textbf{102 (67.1\%)} & \textbf{2.2\%} & \textbf{0.23\%} & \textbf{0.9894 (0.975)} & \textbf{0.084\,ms} \\
\bottomrule
\end{tabular}
}
\end{table*}

\begin{figure*}[t]
\centering
\includegraphics[width=\textwidth]{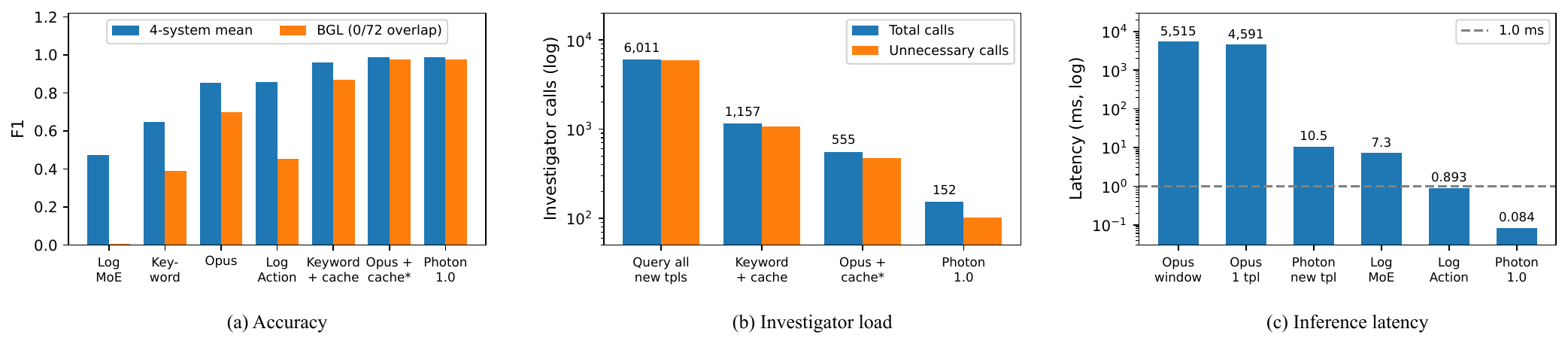}
\caption{Head-to-head comparison across all baselines and Claude Opus: (a)~4-system Mean F1 vs.\ BGL F1; (b)~total and unnecessary investigator calls across 29.7M lines (Photon 1.0 uses $3.65\times$ fewer calls than matched-F1 Opus + Cache and $39.5\times$ fewer than Query-All); (c)~measured inference latency (ms, log scale), showing a $65{,}700\times$ steady-state speedup over direct Opus window classification ($437\times$ faster new-template encoding). *Opus + Cache is shown at its matched-F1 threshold (thr=65, 0.9893 F1); raising its threshold to match Photon's call count (thr=80, 161 calls) drops it to 0.387 F1.}
\label{fig:opus}
\end{figure*}

\subsection{Comparison Against Claude Opus and Simple Baselines}
To measure how far a pretrained 33.4M CPU model with online adaptation goes relative to a frontier cloud LLM, we scored all 4,843 unique templates across the four systems using Claude Opus (0--100 severity prompt, no system names) and measured real single-template (mean 4,591\,ms) and 100-line window (mean 5,515\,ms) inference latencies (Table~\ref{tab:baselines}, Figure~\ref{fig:opus}). In pure zero-shot template ranking, Opus achieves the highest offline AUROC across all four systems (BGL 0.8723 / AP 0.5115, Liberty 0.9380, Spirit 0.9505, Thunderbird 0.9404)---confirming its strength as an alert investigator. Yet as a standalone detector, Opus zero-shot reaches only \textbf{0.8544 Mean F1} with \textbf{22.63\% Win FDR} at its optimal threshold (\texttt{thr=70}). Even when placed inside the same cached-verdict loop, matching Photon's 0.989 F1 (\texttt{thr=65}: 0.9893 F1) requires \textbf{555 investigator calls} (\textbf{3.65$\times$} more total calls and \textbf{4.6$\times$} more unnecessary FP calls than Photon's 152 / 102) and \textbf{2.8$\times$ higher Win FDR} (0.64\% vs.\ 0.23\%), while raising Opus's threshold so it makes roughly as few calls as Photon (\texttt{thr=80}, 161 calls) drops its Mean F1 to \textbf{0.3870}. Photon achieves parity in F1 at \textbf{437$\times$ faster new-template encoding} (10.5\,ms vs.\ 4,591\,ms) and \textbf{65,700$\times$ faster steady-state window inference} (0.084\,ms vs.\ 5,515\,ms).

\subsection{50/50 Split Comparison vs.\ LogMoE and LogAction}
To compare directly against published cross-system baselines under identical chronological 50/50 splits (100-line non-overlapping windows, without peeking at test-set epochs), we reproduced the PyTorch architectures of \textbf{LogMoE}~\cite{logmoe2025} (3 frozen per-source 2-layer LSTM experts + a learned router tuned on 1.0\% of first-half target windows) and \textbf{LogAction}~\cite{logaction2025} (2-layer attention LSTM with active domain adaptation querying 2.0\% of first-half target windows), alongside Photon on the same 50/50 split (Table~\ref{tab:mil_repro} and Figure~\ref{fig:baselines_noise}a).

\begin{table*}[t]
\centering
\small
\caption{Comparison on identical chronological 50/50 splits (100-line windows) and 1-core CPU per-window latency.}
\label{tab:mil_repro}
\resizebox{\textwidth}{!}{%
\begin{tabular}{lrrrrrrr}
\toprule
Method & Budget & BGL F1 & Liberty F1 & Spirit F1 & T-bird F1 & Mean F1 (Win FDR) & 1-Core CPU / Win \\
\midrule
LogMoE (reproduced, 0-shot) & 0.0\% & 0.0083 & 0.8284 & 0.0163 & 0.0001 & 0.2133 (64.70\%) & 7.263\,ms$^\dagger$ \\
LogMoE (reproduced, 1\% tuned) & 1.0\% & 0.0046 & 0.8703 & 0.4019 & 0.6219 & 0.4747 (60.66\%) & 7.263\,ms$^\dagger$ \\
LogAction (reproduced, 2\% ADA) & 2.0\% & 0.4522 & \textbf{0.9988} & 0.9856 & 0.9907 & 0.8568 (2.60\%) & 0.893\,ms$^\dagger$ \\
Photon (50/50 split) & 1.0\% & 0.9611 & 0.9872 & 0.9763 & 0.9991 & 0.9809 (0.63\%) & \textbf{0.068--0.103\,ms} \\
Photon (50/50 split) & 2.0\% & 0.9611 & 0.9872 & 0.9815 & \textbf{0.9998} & 0.9824 (0.63\%) & \textbf{0.068--0.103\,ms} \\
\textbf{Photon Online (no warm-up)} & \textit{0\% warm-up} & \textbf{0.9751} & 0.9957 & \textbf{0.9912} & 0.9956 & \textbf{0.9894 (0.23\%)} & \textbf{0.068--0.103\,ms} \\
\bottomrule
\end{tabular}
}
\\[2pt]\footnotesize{$^\dagger$LSTM/MoE forward pass only with cached template embeddings (excluding raw masking/encoding); Photon includes full raw-byte C masking.}
\end{table*}

BGL is the hardest generalization test: unlike Liberty, Spirit, and Thunderbird (where 1--2 templates account for most anomalies), 42 fault templates in the second half of BGL never appear in the first half. LogAction drops to 0.3003 recall (0.4522 F1) and LogMoE's expert router fails (0.0046 F1), whereas Photon achieves \textbf{0.9611 F1} on BGL (\texttt{novel\_R = 0.9361}, Win FDR 2.51\%) and \textbf{0.9809 / 0.9824 Mean F1 (0.63\% Win FDR)} at 1\%/2\% budgets. On \textbf{LogAction's BGL 20-line 1.02M-line split} (2\% budget), Photon reaches \textbf{0.20\% Win FDR} and \textbf{0.9800 F1} ($P = 0.9980$, $R = 0.9627$, $\mathrm{AP} = 0.9873$), compared to 54.91\% Win FDR and 0.6149 F1 when using dense embeddings alone without n-grams.

\subsection{Single-Core CPU Latency}
\begin{figure*}[t]
\centering
\includegraphics[width=\textwidth]{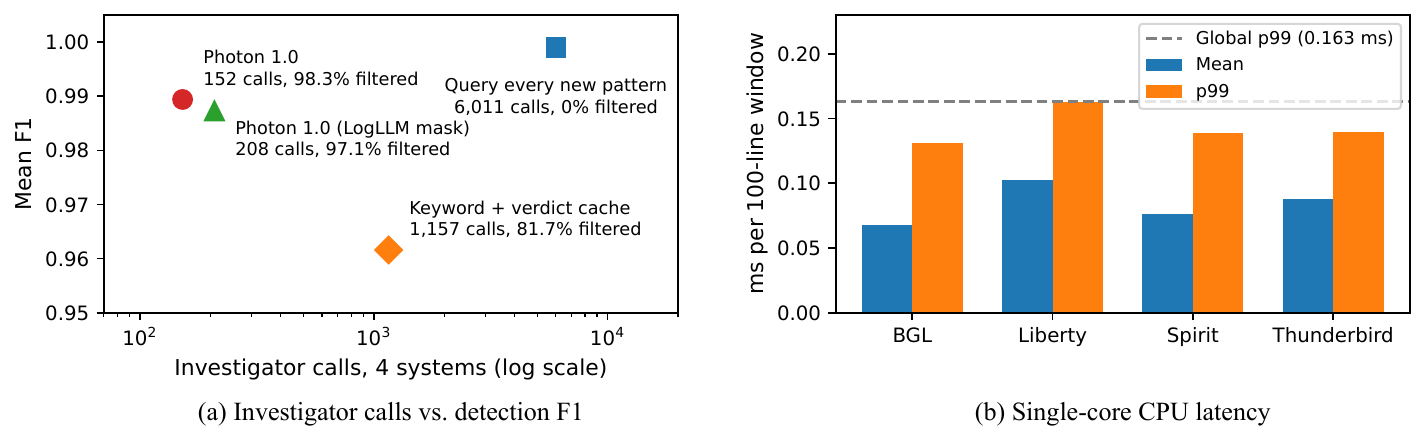}
\caption{(a)~Total investigator calls across all four systems (29.7M lines, log scale) vs.\ Mean F1 and fraction of benign templates filtered silently ($39.5\times$ reduction vs.\ escalating every unseen template). (b)~End-to-end single-core CPU latency (mean and p99 per 100-line window).}
\label{fig:pareto}
\end{figure*}

Measured end-to-end (raw log masking plus scoring) pinned to 1 CPU core, Photon averages \textbf{0.084\,ms per 100-line window} across all four systems with a worst-case global \textbf{p99 of 0.163\,ms}: \textbf{0.0682\,ms} (p99 0.1308\,ms) on BGL, \textbf{0.1026\,ms} (p99 0.1631\,ms) on Liberty, \textbf{0.0761\,ms} (p99 0.1386\,ms) on Spirit, and \textbf{0.0881\,ms} (p99 0.1400\,ms) on Thunderbird---$10\times$ faster than LogAction's LSTM alone (0.893\,ms) and $85\times$ faster than LogMoE's 3-expert LSTM alone (7.263\,ms, Figure~\ref{fig:pareto}). Encoding an unseen template takes 9.2--12.3\,ms FP32 on 1 CPU core plus 0.77\,ms for n-gram hashing.

\section{Ablations and Error Analysis}
\label{sec:ablations}

\subsection{Paraphrase Test}
Frozen cross-system 33.4M encoders were evaluated on a balanced sample of target templates rewritten by an 8B LLM (rewriting wording and syntax while preserving meaning and placeholders):
\begin{itemize}[leftmargin=*]
  \item \textbf{BGL (80 pos, 120 neg):} Original AUROC 0.7669 / AP 0.6925 $\to$ Paraphrase AUROC \textbf{0.7922} ($+0.0253$) / AP \textbf{0.7135} ($+0.0210$), Pearson $r = 0.896$.
  \item \textbf{Thunderbird (10 pos, 120 neg):} Original AUROC 0.9058 / AP 0.3255 $\to$ Paraphrase AUROC \textbf{0.9058} ($0.0000$) / AP \textbf{0.3403} ($+0.0148$), Pearson $r = 0.977$.
\end{itemize}
No drop under paraphrasing confirms genuine semantic generalization rather than string memorization.

\subsection{Noisy-Investigator Robustness}
\begin{figure*}[t]
\centering
\includegraphics[width=\textwidth]{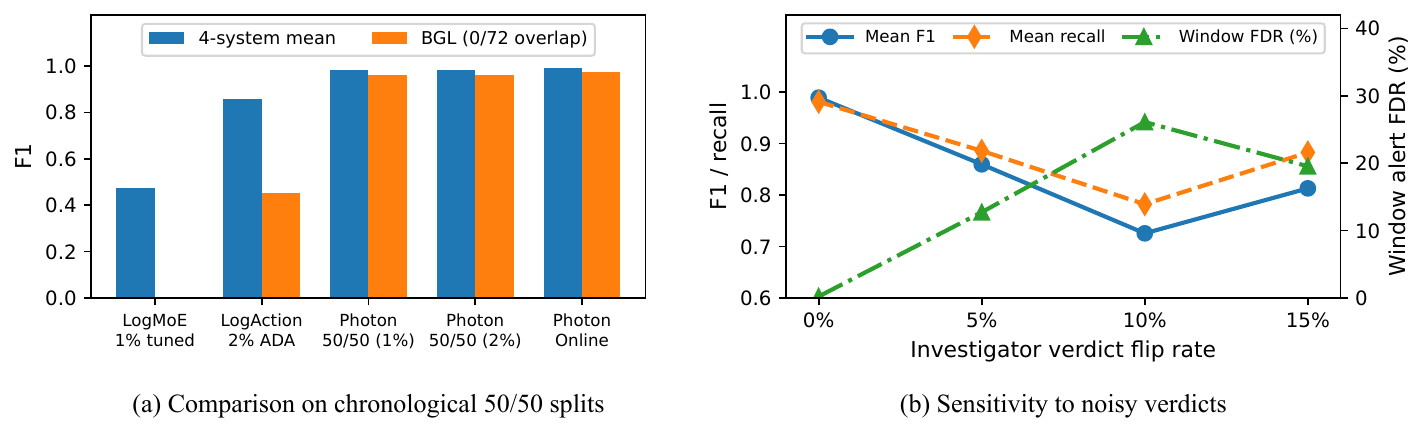}
\caption{(a)~Cross-system comparison on identical chronological 50/50 splits highlighting BGL vs.\ 4-system Mean F1. (b)~Sensitivity of Mean F1, Recall, and Window Alert FDR to investigator verdict errors when verdicts are cached permanently.}
\label{fig:baselines_noise}
\end{figure*}

To test how Photon behaves when an LLM investigator returns imperfect verdicts, we randomly flipped returned verdicts at 5\%, 10\%, and 15\% symmetric error rates plus an asymmetric regime (5\% FN / 10\% FP, 5 seeds each; evaluated against true unmodified window labels; Figure~\ref{fig:baselines_noise}b):

\begin{table*}[t]
\centering
\small
\caption{Sensitivity of Photon 1.0 to imperfect LLM investigator verdicts when verdicts are cached permanently (5 seeds per noisy regime, evaluated against true window labels).}
\label{tab:noise}
\resizebox{\textwidth}{!}{%
\begin{tabular}{lrrrrrr}
\toprule
Investigator Noise Regime & Mean F1 & Mean Recall & Mean Win FDR & Mean Pat FP \% & Mean BenFPR & Mean Calls \\
\midrule
Exact Oracle (0\% flip) & \textbf{0.9894} & \textbf{0.9813} & \textbf{0.23\%} & 73.3\% & 2.24\% & 38.0 \\
5\% symmetric flip & 0.8598 & 0.8860 & 12.73\% & 73.6\% & 2.26\% & 38.1 \\
10\% symmetric flip & 0.7257 & 0.7823 & 26.11\% & 76.1\% & 2.56\% & 41.1 \\
15\% symmetric flip & 0.8131 & 0.8829 & 19.55\% & 79.1\% & 3.20\% & 47.8 \\
Asymmetric (5\% FN / 10\% FP) & 0.8318 & 0.8908 & 19.87\% & 75.6\% & 2.60\% & 41.8 \\
\bottomrule
\end{tabular}
}
\end{table*}

This ablation uncovers an important systems insight: \textbf{caching every verdict permanently amplifies investigator mistakes in proportion to template volume.} While investigator call volume stays low (38--48 calls), a single mislabeled high-frequency template (e.g., a 350k-line dominant fault dismissed once, or a 980k-line benign template marked faulty once) locks in errors across thousands of subsequent windows (explaining the high cross-seed variance on BGL, $0.8078 \pm 0.2281$ at 5\%). Deploying online triage with noisy LLM agents therefore strongly motivates \emph{expiring (TTL) or multi-confirmation caches} (or human sign-off) for high-volume templates.

\subsection{Component Ablations}
Removing individual components confirms that each contributes directly to accuracy or call efficiency:
\begin{itemize}[leftmargin=*]
  \item \textbf{Without \texttt{<0>} preservation or online log levels (unmodified LogLLM masking):} Mean F1 drops from \textbf{0.9894} to 0.9873 (BGL $0.9751 \to 0.9627$), Win FDR rises from 0.23\% to 0.33\%, and mean investigator calls increase by 37\% ($38.0 \to 52.0$).
  \item \textbf{Without n-grams in online Ridge (dense embeddings only, on the baseline encoder):} Adding word, character, and prefix n-grams cuts benign calls by 22\% ($65.5 \to 51.0$) and Win FDR by 27\% ($0.45\% \to 0.33\%$).
  \item \textbf{Without window repetition signals (on the baseline encoder):} Adding window repetition signals ($w_{\mathrm{div}} + w_{\mathrm{burst}}$) raises Mean F1 from $0.9673 \to 0.9871$, raises BGL F1 from $0.8761 \to 0.9694$, and cuts mean calls by 34\% ($83.2 \to 54.8$).
\end{itemize}

\section{Limitations and Future Work}
\label{sec:limitations}
\begin{itemize}[leftmargin=*]
  \item \textbf{When querying every new template suffices:} If the investigator is a cheap, automated, site-aware classifier running on a small static vocabulary, checking every unseen template once catches ultra-rare 1-line faults at $\sim 40\times$ higher call volume. Photon targets costly agentic or human investigators and evolving log vocabularies.
  \item \textbf{Imperfect investigators \& permanent caching:} As Table~\ref{tab:noise} shows, caching every verdict permanently is vulnerable to errors on high-volume templates; replacing hard caches with confidence-weighted or expiring (TTL) caches is a high-leverage next step.
  \item \textbf{Purely contextual anomalies:} Subtle multi-line ordering bugs composed exclusively of routine healthy templates at normal rates remain out of scope for template-plus-repetition scoring.
\end{itemize}

\section{Related Work}
\label{sec:related}

\textbf{Log Parsing and Benchmark Auditing.} Automated log analysis typically begins by normalizing raw log messages into structured templates by masking variable parameters such as IP addresses, timestamps, and identifiers~\cite{he2021survey}. Recent LLM-based pipelines such as LogLLM~\cite{guan2024logllm} standardize regex-based masking across public supercomputer benchmarks. Meanwhile, systematic audits have shown that random offline splits overestimate accuracy and that legacy dataset labels suffer from noise and severe class imbalance~\cite{le2022howfar,landauer2024critical}. Our audit adds a concrete preprocessing finding: replacing literal \texttt{0} with \texttt{<*>} merges normal zero-error counters with real fault templates, while blindly prepending structured log levels hurts zero-shot transfer when \texttt{FATAL} tags appear on normal lines.

\textbf{Classical Deep Log Anomaly Detection.} Early deep-learning detectors learn normal event sequences from historical logs of a single system, including LSTM-based next-event prediction in DeepLog~\cite{du2017deeplog}, template-vector sequence modeling in LogAnomaly~\cite{meng2019loganomaly}, and masked language modeling in LogBERT~\cite{guo2021logbert}. Supervised methods such as LogRobust~\cite{zhang2019logrobust} improve resilience to log instability using semantic template vectors with attention-based Bi-LSTMs. However, empirical evaluations show that both unsupervised and supervised deep models degrade sharply under evolving log vocabularies and cross-system domain shift when labeled target data is absent~\cite{le2022howfar}.

\textbf{Cross-System Transfer and LLM-Based Log Detectors.} To transfer across unseen systems, MetaLog~\cite{zhang2024metalog} applies meta-learning across source systems, LogMoE~\cite{logmoe2025} combines frozen per-source LSTM experts with a learned routing network tuned on target data, and LogAction~\cite{logaction2025} uses active domain adaptation to query informative target windows. In parallel, recent work applies large language models directly via prompting (LogPrompt~\cite{liu2024logprompt}), fine-tuning 7B--8B backbones (LogLLM~\cite{guan2024logllm}), compact LLMs (LogTinyLLM~\cite{ocansey2025logtinyllm}), or in-context reasoning distillation (LogICL~\cite{ye2025logicl}). These approaches either incur high GPU inference latency at runtime or rely on static 50/50 warm-up splits before evaluation. Photon instead pretrains a compact 33.4M-parameter encoder offline and adapts live from the first log line on a single CPU core.

\textbf{LLM Agents for Automated Incident Investigation.} Recent work demonstrates that LLM-based agents can autonomously localize faults, inspect telemetry, and diagnose production incidents---spanning software engineering benchmarks such as SWE-bench~\cite{jimenez2024swebench} and cloud root-cause analysis frameworks including RCACopilot~\cite{chen2024rcacopilot}, RCAgent~\cite{wang2024rcagent}, and AIOpsLab~\cite{chen2025aiopslab}. Photon is designed to sit directly in front of these automated investigators, filtering out over 98\% of normal templates on CPU while learning continuously from their triage verdicts.

\section{Conclusion}
We presented \textbf{Superlog Photon 1.0}, a fast, CPU-first log anomaly detection model built to operate online on unseen systems alongside an automated alert investigator. By combining a pretrained 33.4M-parameter text encoder, zero-preserving log masking, lightweight online linear adaptation, and simple window-level repetition signals, Photon achieves \textbf{0.9894 Mean F1} ($0.9871 \pm 0.0018$ across 3 seeds), \textbf{0.9813 Mean Recall}, and \textbf{0.23\% Window Alert FDR} across 29.7 million log lines from four unseen systems with no offline warm-up phase. It runs end-to-end in \textbf{0.084\,ms per 100-line window on average} (\textbf{0.163\,ms} worst-case p99 on 1 CPU core, $10\times$--$85\times$ faster than reproduced LSTM/MoE baselines), cuts investigator calls by \textbf{39.5$\times$} compared to checking every unseen template (and \textbf{3.65$\times$} compared to Claude Opus at matched F1), and outperforms LogMoE and LogAction on identical 50/50 splits.

\bibliographystyle{unsrtnat}
\bibliography{references}

\appendix
\section{Offline Severity Labeling Prompt}
\begin{lstlisting}
Rate masked log template (<*>=var) alert severity 0-4:
0=normal/cron/session/status/empty;
1=benign/corrected/minor notice;
2=non-fatal warning/auth-denied/retry;
3=serious error/crash/OOM/IO/network failure;
4=critical/fatal/kernel-panic/uncorrectable-hardware/node-halt.
Output 1 digit (0-4).
\end{lstlisting}
Single forward pass with thinking disabled (\texttt{<think>\textbackslash n\textbackslash n</think>\textbackslash n\textbackslash n}), reading next-token logits at digit token IDs \texttt{0..4}.

\end{document}